\pdfoutput=1
\documentclass[letterpaper]{article}
\usepackage{aaai2027}
\usepackage[hyphens]{url}
\usepackage{graphicx}
\usepackage{natbib}
\usepackage{latexsym}
\usepackage[T1]{fontenc}
\usepackage[utf8]{inputenc}
\usepackage{microtype}
\usepackage{multirow}
\usepackage{booktabs}
\usepackage{amsmath}
\usepackage{amssymb}
\usepackage{placeins}
\graphicspath{{figures/}}
\title{VideoFS: Agentic Long-Form Video Understanding via File-System Workspaces}

\author{
    Zetong Zhao\textsuperscript{\rm 1}\thanks{Work done during the internship at Metastone.},
    Pengyu Wang\textsuperscript{\rm 1},
    Benfeng Xu\textsuperscript{\rm 1,3}\thanks{Project lead.}\\
    Shaohan Wang\textsuperscript{\rm 1},
    Zheren Fu\textsuperscript{\rm 1}\corresponding,
    Licheng Zhang\textsuperscript{\rm 2}
}
\affiliations{
    \textsuperscript{\rm 1}University of Science and Technology of China\\
    \textsuperscript{\rm 2}Institute of Automation, Chinese Academy of Sciences\\
    \textsuperscript{\rm 3}Metastone Technology, Beijing, China\\
    \{zhaozetong, wangpengyu, wsh2000\}@mail.ustc.edu.cn\\
     benfeng@ustc.edu.cn,fzr@ustc.edu.cn, licheng.zhang@ia.ac.cn
}

\begin{document}
\maketitle

\begin{abstract}
Long-form video understanding remains challenging for multimodal large language models. Videos often exceed practical context windows, while question-relevant evidence is sparse, temporally dispersed, and may depend on fine-grained visual details.
We find that a file-system workspace offers a simple and effective way to address these challenges.
We introduce VideoFS, which materializes each video into a searchable, time-organized textual workspace that provides a low-cost representation of the full timeline.
Rather than repeatedly processing the entire video, the agent iteratively searches and reads the workspace to locate relevant evidence and follows temporal addresses to navigate the timeline.
Because textual materialization inevitably loses visual information, VideoFS incorporates visual verification, allowing the agent to revisit the corresponding source frames when textual evidence is insufficient.
To fairly evaluate agent methods, we compare complete systems using the same backbone and tool models within each setting.
Across three backbones, VideoFS matches or outperforms the strongest baselines on Video-MME v2 while maintaining low online latency, and leads the strongest baseline by 8.4 points on LVBench.
Ablations show that temporal addresses improve evidence navigation, while visual verification mitigates the information loss introduced by textual materialization.
\end{abstract}

\begin{links}
    \link{Code}{https://github.com/zhaozetong/videofs}
\end{links}

\section{Introduction}

Recent vision-language models achieve strong results on short-form video tasks~\citep{fu2025video,tang2025video}.
\begin{figure}[t]
    \centering
    \includegraphics[width=1.0\columnwidth]{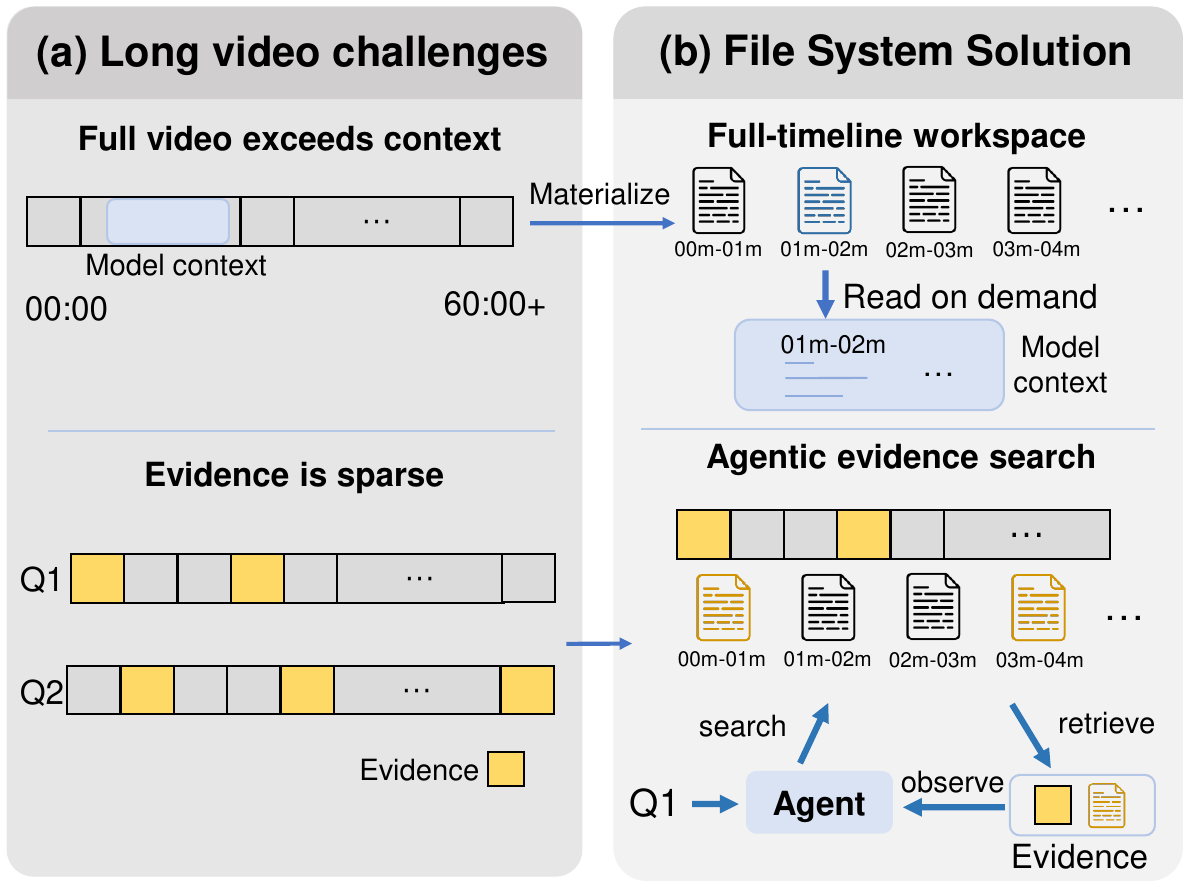}
    \caption{The motivation of our paper. (a) A long-form video contains far more frames than a model's context window can hold, so the model can only see a fraction of the video at a time. We materialize the whole video into a plain-text workspace of time-named files. Because text carries video content far more compactly than frames, the full video can be represented outside the context window and read on demand. (b) The evidence in a long video is sparse and temporally dispersed, so no fixed reading order can reliably reach it. The workspace gives the agent an external space in which to search the text over multiple rounds, locate candidate evidence, and, when necessary, return to the corresponding source frames for visual verification.}
    \label{fig:positioning}
\end{figure}
Yet when video durations extend to tens of minutes or hours, their comprehension degrades sharply.
Long-form video understanding is hard for several compounding reasons.
Frame counts quickly exceed any fixed context window.
The relevant evidence is often sparse and temporally dispersed. On LVBench~\citep{wang2025lvbench}, the annotated evidence lasts a median of 18 seconds, and for 60\% of the questions it spans at most 1\% of the timeline.
Moreover, some questions turn on a fine-grained visual detail such as a number on a screen or a brief gesture.
Existing work tackles these challenges along several fronts.
Frame selection, multi-rate sampling, and context extension methods let the model see more of the video by choosing informative frames, sampling at different temporal rates, or enlarging the context window~\citep{song2026ktv,yu2024self,xu2024slowfast,zhang2024longva}.
Token compression methods make each frame cheaper to represent, so that more frames fit within the same context budget~\citep{tao2025dycoke,li2024llamavid}.
Retrieval-augmented methods build offline video databases and retrieve query-relevant auxiliary evidence to complement sampled visual inputs~\citep{luo2026video}.
Streaming methods process the video incrementally and maintain memory banks that accumulate information across the viewing~\citep{song2024moviechat,he2024malmm}.
These techniques improve how much video a single model call can cover, but most rely on either a representation fixed before reasoning or a one-shot query-conditioned selection. They do not generally allow the model to iteratively revise what to inspect as evidence accumulates.
A growing line of work therefore turns to agent-based approaches, where the model dynamically decides what to examine based on the question~\citep{wang2024videoagent,zhang2026deep}.
These approaches demonstrate that organizing video evidence externally and letting an agent acquire it step by step is an effective paradigm.
We find that a file-system workspace offers a simple and effective solution (Figure~\ref{fig:positioning}).
A generic textual description inevitably misses question-specific details, but it costs far fewer tokens than video frames, enough to cover the entire video. The agent searches the text to locate sparse evidence and returns to the source frames when finer detail is needed.

We propose \textbf{VideoFS} to instantiate this idea.
In an offline stage, VideoFS materializes each video into a searchable, time-organized plain-text workspace.
Each minute of video becomes one file whose name encodes its time range, such as \texttt{09m00s-10m00s.txt}.
At inference time, rather than repeatedly processing the entire video, the agent searches the workspace, reads candidate files, and revises its exploration strategy when the accumulated evidence remains insufficient.
When text alone is insufficient, the agent hands the same temporal address to \texttt{browse\_frames} and \texttt{inspect\_frames} to revisit the corresponding source frames for visual verification.
Textual localization, temporal navigation, and visual verification thus form a single continuous evidence path.

For fair comparison, we run all methods under the same backbone with aligned supporting models, while each method retains its prompts and control flow.
On accuracy, VideoFS matches the strongest baseline with GPT-5-mini on the no-subtitle Video-MME v2 long subset and leads by 4.6 and 5.6 points under two Qwen3-VL backbones; on LVBench it leads by 8.4 points.
On efficiency, it matches the top accuracy on complete Video-MME v2 at less than half the online latency.
LVBench provides evidence-interval annotations that let us measure localization directly. The analysis shows that VideoFS reaches the annotated evidence on most questions while accessing only a small fraction of the timeline.
Controlled interventions show that temporal addresses lower the cost of reaching evidence, while disabling source-frame access degrades accuracy and substantially increases search cost.

Our contributions are as follows.
\begin{itemize}
    \item We propose VideoFS, which materializes long videos into searchable, time-organized plain-text workspaces, so that an agent can locate evidence over the entire video with generic search-and-read operations, and fall back to the source frames when text is insufficient.
    \item Under model-aligned complete-system comparison, VideoFS stays competitive across three backbones and multiple benchmarks. On complete Video-MME v2 with GPT-5-mini, it substantially lowers online latency relative to the strongest comparable baseline.
    \item We analyze why the design works. Evidence-interval annotations show that the workspace reaches sparse evidence while accessing only a small fraction of the timeline.
    Controlled interventions show that temporal addressing makes evidence navigation economical, while source-frame verification recovers the question-specific details that a generic caption cannot anticipate.
\end{itemize}

\begin{figure*}[t]
    \centering
    \includegraphics[width=\textwidth]{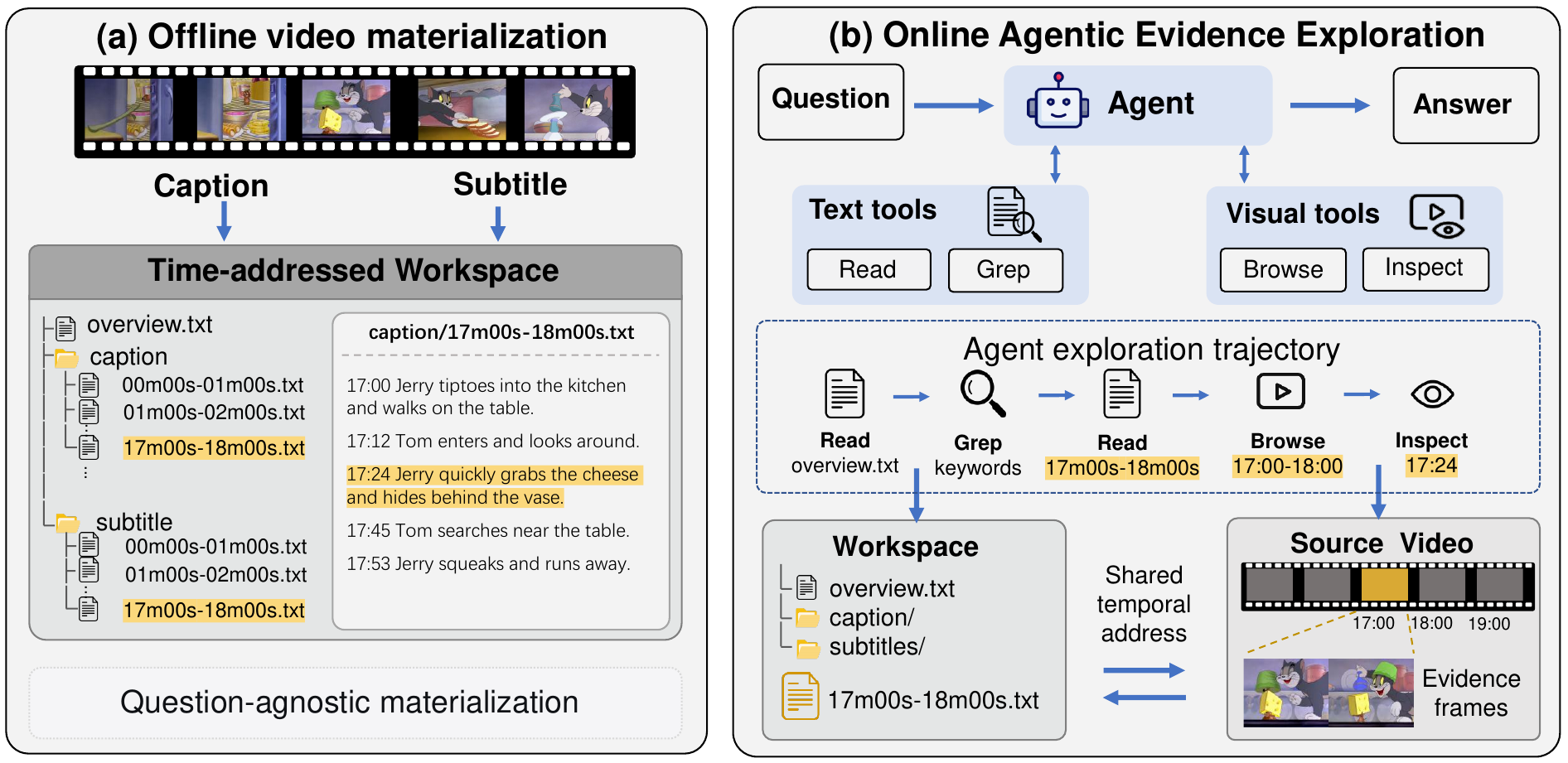}
    \caption{The two stages of VideoFS. (a) Offline, a video is materialized into a plain-text workspace of caption and subtitle files. Both filenames and lines carry timestamps, so every piece of text is addressed to a location in the source video. The build is question-agnostic, so the text is generic and may miss details a specific question needs. (b) Online, the agent freely calls tools to gather evidence. In a typical trajectory, it first searches and reads the workspace with text tools to locate where the evidence lies. When finer evidence is needed or the text evidence requires verification, it invokes visual tools at the same interval. This link is enabled by the shared temporal address between workspace files and source video. The figure shows one such trajectory.}
    \label{fig:pipeline}
\end{figure*}

\section{Related Work}
\label{sec:related}

\paragraph{Long-form video understanding.}
When video exceeds the context window, existing methods take three main routes to cover more content in a single model call.
Frame selection methods choose informative keyframes or extend the context window to accommodate more frames~\citep{song2026ktv,yu2024self,zhang2024longva}. Token compression methods reduce the visual tokens per frame so that more frames fit within a fixed context~\citep{tao2025dycoke,li2024llamavid}. Retrieval-augmented methods retrieve query-relevant auxiliary evidence from an offline video database to complement sampled visual inputs~\citep{luo2026video}. Streaming approaches such as MovieChat~\citep{song2024moviechat} maintain evolving memory banks to process arbitrarily long videos incrementally.
Unlike dynamic adaptation across execution phases in continuous control~\citep{guo2026phaselora}, most of these video methods rely on static representations or fixed selection rules during inference.
Video-MME~\citep{fu2025video}, LVBench~\citep{wang2025lvbench}, and MLVU~\citep{zhou2025mlvu} evaluate long-video capabilities across durations and reasoning types.

\paragraph{Agentic video understanding.}
Video agents let the model dynamically decide what to examine based on the question. They differ mainly in what structure the video is prepared into and what operations the agent uses.
Early approaches retrieve frames through embedding search~\citep{wang2024videoagent} or augment a text document with key-frame information~\citep{ma2025drvideo}.
Subsequent work introduces richer structures: hierarchical feature trees~\citep{wang2025videotree,yin2026hierarchical}, multi-granular caption databases with tool-driven search~\citep{zhang2026deep,lin2026videoseek}, evolving layered memories~\citep{yin2025videoarm,zuo2026videolucy}, and multi-agent collaboration~\citep{chen2025lvagent,wang2025active}.
These systems collectively validate the paradigm of letting an agent acquire video evidence step by step. VideoFS follows this paradigm, exploiting the low cost of textual descriptions to cover the entire video and maintaining a link to the source frames through shared temporal addresses.

\paragraph{File-system workspaces for agents.}
In coding and long-horizon research, file systems already serve as persistent external workspaces for agents.
SWE-Agent~\citep{yang2024swe} and OpenHands~\citep{wang2024openhands} let agents read, write, and search code files to maintain task state across steps. FS-Researcher~\citep{zhu2026fs} accumulates research evidence across sessions in a persistent file workspace, and A-RAG~\citep{du2026rag} organizes large document collections through hierarchical retrieval interfaces.
These works demonstrate that a file system is an effective substrate for agents to manage external state, but the content they handle is textual by nature.
Video is not. Visual and temporal content must first be materialized into searchable text while staying connected to the original medium. VideoFS addresses this materialization-and-linking problem and evaluates the resulting plain-text workspace for long-video question answering.

\section{Method}
\label{sec:method}

\subsection{Overview}

Let \(V\) be a video of duration \(D\), and let \(q\) denote a multiple-choice question with options \(\{o_1,\ldots,o_K\}\).
VideoFS separates video-dependent preparation from question-dependent reasoning (Figure~\ref{fig:pipeline}).
An offline materializer applies the mapping
\begin{equation}
    \mathcal{M}: V \rightarrow \mathcal{W},
    \label{eq:materialization}
\end{equation}
where \(\mathcal{W}\) is a plain-text workspace built once per video and reused by all of its questions.
At inference time, an online agent explores \(\mathcal{W}\) with text-search and file-reading tools, autonomously adapting its search strategy to the question, and inspects the corresponding source frames through visual tools when text alone is insufficient.
The agent iterates until it commits to a final answer or reaches a step cap.

The workspace design addresses the three challenges through three corresponding properties. The full video is materialized as low-cost text outside the model's context window and read on demand, resolving the capacity problem. The text is directly searchable, letting the agent locate sparse evidence across the entire video. Every textual observation carries a temporal address that maps back to the source video, so a textual localization can be handed directly to visual tools to recover the fine-grained details that the generic description missed.

\subsection{Video Materialization}

\paragraph{Temporal segmentation.}
The video is represented at two temporal scales.
A root span covering \([0,D]\) supports a whole-video overview, and fixed windows of \(w=60\) seconds form the segment-level workspace.
A trailing window shorter than \(0.3w\) is merged into the preceding segment.
This minute-level partition keeps the number of files manageable while preserving a direct correspondence between workspace locations and the source timeline.

\paragraph{Content extraction.}
For each segment \(s_i\), a captioning VLM receives up to \(N_f=40\) uniformly sampled frames and produces a description,
\begin{equation}
    c_i=\phi_{\mathrm{VLM}}\!\left(\operatorname{sample}(V,s_i,N_f)\right).
    \label{eq:caption}
\end{equation}
A separate call over at most 40 frames from the whole video produces a global overview.
The cap of \(N_f\) is set by the GPU memory of the locally deployed captioning model.
These captions are produced once offline from a generic, question-agnostic prompt, so they cannot anticipate the fine-grained details a particular question will need. This gap is left for source-frame inspection to close at inference time.
When subtitles are available, they are assigned to the same one-minute segments as the captions according to their timestamps, maintaining consistent temporal granularity.
Because captions and subtitles are produced independently, the same workspace can be used for evaluations both with and without subtitles.

\paragraph{Workspace construction.}
The extracted information is written under one directory per video.
The root holds metadata and \texttt{overview.txt}, while the \texttt{caption/} and \texttt{subtitle/} directories hold files such as \texttt{09m00s-10m00s.txt}.
Filenames encode temporal ranges, and frame references inside captions are converted to sentence-level timestamps, so that every line of the workspace carries a temporal address into the source video.
The workspace carries no index. It is an ordinary directory of plain-text files, so standard file-system operations apply directly and search reduces to lexical matching over the text, with captions and subtitles kept in separate directories so that searches can be scoped by modality.
Across the 800 videos of complete Video-MME v2, a workspace averages about 11 caption files and 198 lines of descriptive text, totaling 20.8 million characters over the benchmark.
A single video's workspace averages roughly 26K characters (about 6.5K tokens), whereas feeding the same video to a vision model at 1\, fps typically requires tens of thousands of visual tokens, a cost gap of more than an order of magnitude.

\subsection{Online Evidence Exploration}

At the start of each question, the agent receives the question, the metadata, the overview, the workspace file listing, and the tool specifications.

\paragraph{Text search and reading.}
\texttt{grep} searches workspace files for a keyword and returns matching lines with their file paths.
\texttt{read\_file} retrieves a range of lines from one file, and \texttt{read\_files} reads up to five files in one call, useful for expanding around a search hit or comparing distant segments.
\texttt{write\_note} saves intermediate findings to a per-question scratchpad, which is cleared between questions.

\paragraph{Source-frame inspection.}
Two visual tools keep the source video reachable.
\texttt{browse\_frames} samples 32 frames over a requested interval to survey a scene.
\texttt{inspect\_frames} samples five high-resolution frames around a timestamp for fine detail.
Both take a question-specific visual prompt, so the visual verification is question-specific whereas the textual workspace is question-agnostic.
In practice, visual verification is typically guided by the candidate intervals that text search has identified.

\paragraph{Agent loop.}
The agent operates in a think-then-act loop. At each step \(i\), the policy selects an action based on the question, the tool interface, and the accumulated history,
\begin{equation}
    a_i=\pi_\theta(q,\mathcal{I},H_i), \quad
    r_i=\operatorname{exec}(a_i,\mathcal{W},V),
    \label{eq:agent}
\end{equation}
where \(\mathcal{I}\) denotes the available tools, \(r_i\) the returned observation, and \(H_i=\{(a_j,r_j):j<i\}\) the interaction history.
The loop ends when the model emits a final answer and is capped at 50 steps on Video-MME v2 and 15 on LVBench.
The system prompt describes when each operation is useful without prescribing an order.
If the cap is reached without an answer, the tool interface is closed and the model must commit based on the accumulated evidence.

\section{Experiments}
\label{sec:experiments}

We first test whether the file-system workspace supports consistent long-video understanding across backbones and benchmarks, then report its cost, and finally analyze which properties of the workspace drive the results.
Controls on subtitles and video length further bound the findings, and a case study shows the full reasoning process.

\begin{figure}[t]
    \centering
    \includegraphics[width=\columnwidth]{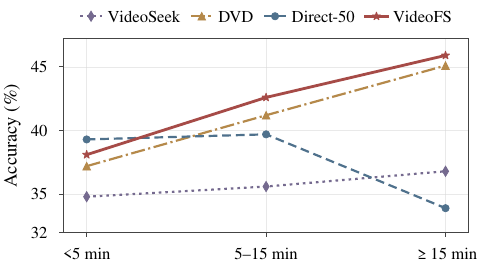}
    \caption{Video-MME v2 accuracy (\%) by video duration (GPT-5-mini, without subtitles). Direct inference is competitive on short videos but degrades as duration increases, while VideoFS and DVD improve steadily with length.}
    \label{fig:duration}
\end{figure}

\begin{table*}[t]
  \centering
  \small
  \setlength{\tabcolsep}{3.5pt}
  \renewcommand{\arraystretch}{1.05}
  \begin{tabular*}{\textwidth}{@{\extracolsep{\fill}}lrrrrrrr@{}}
    \toprule
    \textbf{Method}
      & \multicolumn{4}{c}{\textbf{Video-MME v2 Long}}
      & \multicolumn{2}{c}{\textbf{Video-MME v2 Full}}
      & \textbf{LVBench} \\
    \cmidrule(lr){2-5}\cmidrule(lr){6-7}\cmidrule(l){8-8}
      & \shortstack{\textbf{GPT-5-mini}\\\textbf{w/o subs.}}
      & \shortstack{\textbf{GPT-5-mini}\\\textbf{w/ subs.}}
      & \shortstack{\textbf{Qwen3-VL-235B}\\\textbf{w/o subs.}}
      & \shortstack{\textbf{Qwen3-VL-30B}\\\textbf{w/o subs.}}
      & \shortstack{\textbf{GPT-5-mini}\\\textbf{w/o subs.}}
      & \shortstack{\textbf{GPT-5-mini}\\\textbf{w/ subs.}}
      & \shortstack{\textbf{GPT-5-mini}\\\textbf{w/o subs.}} \\
    \midrule
    Direct (50 frames) & 33.9 & 48.5 & \underline{32.7} & 25.8 & 38.5 & 47.3 & 50.5 \\
    VideoAgent & 27.1 & 29.8 & 19.7 & 16.3 & 29.9 & 34.4 & 37.3 \\
    DrVideo & 30.8 & 38.8 & 28.3 & \underline{28.1} & 29.6 & 35.8 & -- \\
    VideoTree & 33.9 & 43.9 & 28.1 & 24.8 & 35.8 & 43.2 & 49.3 \\
    EGAgent & -- & 42.3 & -- & -- & -- & 40.1 & -- \\
    VideoSeek & 36.8 & 50.5 & 29.8 & 24.2 & 35.7 & \underline{48.2} & 46.1 \\
    DVD & \underline{45.1} & \textbf{57.1} & 32.4 & 26.5 & \underline{41.5} & \textbf{48.9} & \underline{61.5} \\
    \textbf{VideoFS} & \textbf{45.9} & \underline{53.0} & \textbf{37.3} & \textbf{33.7} & \textbf{42.8} & \textbf{48.9} & \textbf{69.9} \\
    \bottomrule
  \end{tabular*}
  \caption{Accuracy (\%) of all methods on Video-MME v2 and LVBench under different backbones. 
  Video-MME v2 Long consists of videos in Video-MME v2 longer than 15\, minutes. 
  LVBench includes videos ranging from 30\,minutes to over 2\,hours (median 54\,min\,53\,s). 
  ``w/o subs.'' and ``w/ subs.'' denote settings without and with subtitles. 
  \textbf{Bold}: best; \underline{underline}: second best.
  }
  \label{tab:main}
\end{table*}

\subsection{Experimental Setup}
\label{sec:setup}

\paragraph{Benchmarks.}
Video-MME v2 contains 800 videos and 3,200 eight-choice questions, and we report its complete benchmark both with and without the benchmark-provided subtitles~\citep{fu2026video}.
Because our focus is long-form video, we additionally take every video of at least 15 minutes, obtaining a long subset of 152 videos and 608 questions that serves as the primary comparison setting.
The primary comparison and the design analyses use no subtitles, so that evidence comes from the visual content itself rather than the provided speech transcripts.
Subtitle results are still reported in Table~\ref{tab:main}, both as a standard condition and because they reveal an important boundary.

We also evaluate cross-benchmark transfer on LVBench, whose videos are longer on average~\citep{wang2025lvbench}.
Because constructing the workspace for all 103 videos would be time-consuming and costly, we subsampled the benchmark by sorting its video identifiers and retaining every third one. The resulting fixed subset has 35 videos and 525 questions and is used for all LVBench experiments in this paper.
We additionally probed two earlier benchmarks, the 300-question Video-MME Long split and a 500-question EgoSchema subset, and found that GPT-5-mini answers 47.7\% and 42.2\% of their questions from the question and options alone~\citep{fu2025video,mangalam2023egoschema}, far above chance, so their scores partly reflect prior knowledge and option elimination rather than video understanding.
The corresponding question-only accuracy is 18.75\% on the Video-MME v2 long subset, against an eight-choice chance rate of 12.5\%, and 25.33\% on LVBench, close to the four-choice chance rate of 25\%, which is why we adopt these two as the primary benchmarks.

\paragraph{Implementation details.}
The three backbones are GPT-5-mini, Qwen3-VL-235B-A22B-Instruct, and Qwen3-VL-30B-A3B-Instruct~\citep{openai2025gpt5,bai2025qwen3}.
All models use temperature 0, and GPT-5-mini additionally uses medium reasoning effort.

\paragraph{Comparison protocol.}
We compare 50-frame Direct inference, VideoAgent~\citep{wang2024videoagent}, DrVideo~\citep{ma2025drvideo}, VideoTree~\citep{wang2025videotree}, DVD~\citep{zhang2026deep}, VideoSeek~\citep{lin2026videoseek}, and EGAgent~\citep{rege2026agentic} when its required transcript and entity graph are available.
50-frame direct inference uniformly samples 50 frames from the video, resizes them to a short side of 512 pixels, and feeds them sequentially to the model in a single round of direct inference.

Each baseline starts from the authors' released code and retains its own evidence pipeline, from video segmentation and materialization to prompting and control flow.
To ensure a fair comparison in which accuracy reflects method design rather than model choice, we unify the backbone and tool models: offline captioning uniformly uses Qwen3-VL-8B; embeddings, whether visual or textual, uniformly use Qwen3-VL-Embedding-8B; and methods that call visual tools during inference (e.g., DVD, VideoSeek) use the same model as the backbone.
When a smaller model occasionally produces an empty or malformed prediction, the method's own retry logic is invoked. Predictions that remain invalid after retries are counted as incorrect.

\subsection{Performance across Backbones and Benchmarks}

Table~\ref{tab:main} shows the accuracy across different backbones, benchmarks, and subtitle conditions.
On the primary no-subtitle long subset, VideoFS and DVD are nearly tied under GPT-5-mini at 45.9\% and 45.1\%.
Under both Qwen3-VL backbones, VideoFS ranks first, leading the strongest baseline in each column by 4.6 and 5.6 points.
Notably, the strongest alternative changes with the backbone, from DVD under GPT-5-mini to Direct under 235B and to DrVideo under 30B.
Backbone choice thus materially affects cross-system comparisons, and no single backbone is representative.
VideoFS nevertheless ranks first or remains nearly tied across the no-subtitle settings, indicating that the design transfers across backbones.
Nor is this advantage restricted to the long video subset.
On Video-MME v2 without subtitles, VideoFS scores 42.8\% against DVD's 41.5\% and Direct's 38.5\%.
On the pre-specified LVBench subset, VideoFS reaches 69.9\% against 61.5\% for DVD and 50.5\% for Direct.
The consistency across backbones and benchmarks supports the file-system workspace as a viable evidence workspace for long-video agents.

The accuracy advantage comes with a substantial efficiency gain.
On the no-subtitle long subset, VideoFS takes 139.5 seconds per question online, against 421.8 for DVD and 999.9 for VideoSeek.
On the complete Video-MME v2, the gap remains large: 119 seconds against 258 for DVD.
Offline, VideoFS materializes a workspace in 115 seconds per video, while DVD's database construction takes 492 seconds.
VideoFS thus matches or exceeds the top accuracy at roughly one-third of DVD's online cost on long videos.

\subsection{Evidence Localization}

\paragraph{Measurement.}
The previous two subsections report accuracy and cost, but neither shows whether VideoFS is actually good at locating evidence.
LVBench annotates the interval containing the evidence for each question. Video-MME v2 has no such annotations, so this audit is confined to LVBench.
For a strict same-question comparison, Table~\ref{tab:evidence} retains the intersection of 254 questions on which all six methods produced nonempty visual evidence, and counts source frames alone.
The intervals are short, so evidence is unlikely to be reached by accident.
For Table ~\ref{tab:evidence}, we discretize each timeline into one-second units and count only the source frames each method inputs or views.
Hit reports whether those units intersect the annotated interval, and Time is the per-question union duration of the touched units in seconds. Accuracy, Hit, and Time are computed over the same 254 questions, whereas Prec.\ and Rec.\ are macro-averaged over the 210 questions whose annotation spans a nonzero interval, since the remaining 44 mark a single instant for which recall is undefined.
Each sampled source frame contributes a one-second evidence unit, with overlapping units counted only once. Time measures the total duration of these units.

Three questions follow: who reaches the evidence and at what cost, when VideoFS decides text is enough, and how precisely it verifies when text is not.

\begin{table}[t]
  \centering
  \small
  \setlength{\tabcolsep}{3.1pt}
  \renewcommand{\arraystretch}{1.04}
  \begin{tabular*}{\columnwidth}{@{\extracolsep{\fill}}lrrr@{}}
    \toprule
    \textbf{Configuration} & \textbf{Acc.} & \textbf{Time (s)} & \textbf{Tok. (K)} \\
    \midrule
    \textbf{VideoFS} & \textbf{45.9} & 139.5 & 65.1 \\
    No temporal addresses & 44.4 & 150.3 & 93.4 \\
    No source-frame access & 42.9 & 265.4 & 139.3 \\
    No agent loop & 42.1 & 11.7 & 11.7 \\
    \bottomrule
  \end{tabular*}
  \caption{Ablation on Video-MME v2 Long (GPT-5-mini, without subtitles). ``No temporal addresses'' removes all time information from filenames and caption text. ``No source-frame access'' disables visual tools. ``No agent loop'' feeds the full workspace text to the backbone in a single call. Time: online seconds per question. Tok.: prompt tokens (K) per question.}
  \label{tab:design}
\end{table}

\paragraph{Which systems reach the evidence.}
Reaching the evidence is necessary but not sufficient.
On this strict same-question set, VideoFS uses only 20.9 seconds of visual evidence on average yet obtains the highest hit rate, 55.5\%.
VideoSeek, DVD, and VideoTree use 67.6, 40.8, and 113.3 seconds for hit rates of 53.1\%, 50.0\%, and 49.6\%, respectively; VideoAgent uses only 12.3 seconds but reaches just 24.8\%.
These numbers are therefore a diagnostic, not a ranking. What separates the systems is the cost of reaching evidence and the quality of the look that follows.

\paragraph{When VideoFS decides text is enough.}
The following analysis covers all 525 questions and counts both accessed text and viewed frames. Inside VideoFS, the text layer does the localizing, and the agent judges when text is already enough.
On about half of the questions, it never calls a visual tool, and the text alone works better than its average: it hits the annotated interval 84.5\% of the time against 80.8\% overall, and accuracy reaches 76.9\%.
On the other half, accuracy is 61.3\%, but this does not mean verification hurts.
The agent chooses the split itself and routes the questions it finds hard to the visual path.
The division of labor is therefore explicit: answer from text where text suffices, and pay for vision only where it does not.
The interventions that follow show that removing the visual path lowers accuracy, so this routing is not merely a way to save cost.

\paragraph{How precisely it verifies.}
Table~\ref{tab:evidence} counts only source frames on the same 254 questions where all six methods obtained nonempty visual evidence.
VideoFS uses about half as much visual evidence time as DVD, 20.9 versus 40.8 seconds, yet reaches the evidence more often, 55.5\% against 50.0\%, and at much higher precision, 37.0\% against 27.7\%.
Its recall is slightly lower, for the same reason that broad coverage buys recall for DVD.
These are the questions the agent itself judged text insufficient for.
These two layers form a complementary cost structure: a full workspace takes about 6.5K tokens, supporting broad text access at low cost. Visual verification covers only 20.9 seconds on average, yet achieves the highest precision in the table.

\subsection{Design Analysis}
With competitiveness and evidence localization established, we now ask which design properties of the workspace drive these results.
Table~\ref{tab:design} answers this by removing one component at a time, all under GPT-5-mini on the no-subtitle Video-MME long subset.

\paragraph{Temporal addresses.}
Removing temporal addresses from filenames and text shifts accuracy only from 45.9\% to 44.4\%, but prompt tokens rise from 65.1K to 93.4K and online time increases.
The agent compensates with broader search but at substantial cost. 
Without timestamps, a search hit no longer maps to a source-frame interval, so the agent must inspect far more frames before it can verify. 
Temporal addresses thus make evidence localization substantially more efficient rather than more accurate.

\paragraph{Source-frame access.}
Disabling source-frame access drops accuracy to 42.9\% while nearly doubling online time and more than doubling prompt tokens.
On the complete 3,200-question benchmark the same intervention drops accuracy from 42.8\% to 39.8\%, so the effect is not specific to the long subset.
The additional time and tokens go into broader text search for details that the generic captions never recorded, so the extra effort brings no return.
Together with the temporal-address intervention, this reveals complementary roles: temporal addresses govern how efficiently evidence is reached, and source-frame access governs what evidence can ultimately be obtained.

\paragraph{Agent loop.}
Removing the agent loop and feeding the full workspace text in a single call already reaches 42.1\%, above every baseline in this setting except DVD. This shows that the materialized workspace is an effective representation on its own.
Matching the strongest baseline, however, requires the interactive loop, which adds a further 3.8 points at roughly twelve times the time and more than five times the prompt tokens.
The single-call mode is therefore the low-latency operating point, and interactive exploration the high-accuracy one, serving different deployment needs.

\begin{table}[t]
  \centering
  \small
  \setlength{\tabcolsep}{3pt}
  \renewcommand{\arraystretch}{1.05}
  \begin{tabular*}{\columnwidth}{@{\extracolsep{\fill}}lrrrrr@{}}
    \toprule
    \textbf{Method} & \textbf{Acc.} & \textbf{Hit} & \textbf{Time (s)} & \textbf{Prec.} & \textbf{Rec.} \\
    \midrule
    Direct (50 frames) & 47.2 & 39.4 & 50.0 & 9.4 & 1.8 \\
    VideoAgent & 32.3 & 24.8 & 12.3 & 10.2 & 1.4 \\
    VideoTree & 39.8 & 49.6 & 113.3 & 10.6 & 5.7 \\
    VideoSeek & 40.9 & \underline{53.1} & 67.6 & 21.4 & 15.1 \\
    DVD & \underline{54.3} & 50.0 & 40.8 & \underline{27.7} & \textbf{22.8} \\
    \textbf{VideoFS} & \textbf{61.8} & \textbf{55.5} & 20.9 & \textbf{37.0} & \underline{19.6} \\
    \bottomrule
  \end{tabular*}
  \caption{Evidence localization on LVBench. We report question accuracy (Acc.), the percentage of questions where the visual inspection reaches the evidence interval (Hit), average visual inspection time per question (Time), and the precision (Prec.) and recall (Rec.) of evidence localization.}
  \label{tab:evidence}
\end{table}

\begin{figure*}[t]
    \centering
    \includegraphics[width=\textwidth]{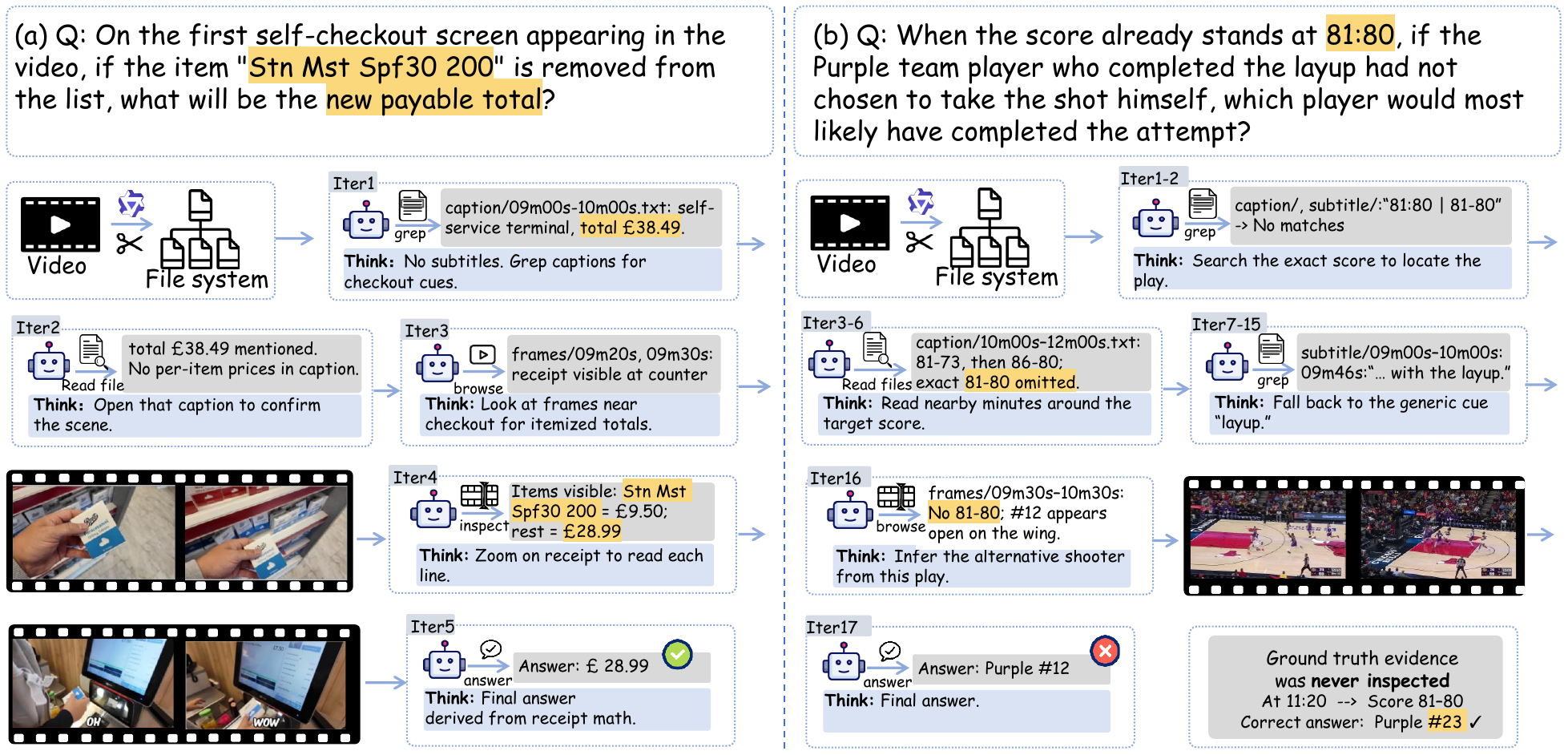}
    \caption{\textbf{Case study.} (a) The agent greps the captions to localize a checkout event from 09:00 to 10:00, finds only the total price in the text, and inspects the linked frames to recover the missing item price, yielding \(38.49-9.50=28.99\). (b) The exact 81--80 score anchor is absent from both captions and subtitles. The agent falls back to the generic cue ``layup,'' inspects an unrelated interval, and predicts Purple \#12. The ground-truth evidence at 11:20, which was never inspected, instead indicates Purple \#23.}
    \label{fig:case}
\end{figure*}

\subsection{Evaluation Scope}


\paragraph{Short-video boundary.}
Figure~\ref{fig:duration} plots accuracy across three duration bins on Video-MME v2.
That gap moves monotonically with duration: VideoFS trails Direct inference by 1.2 points on videos under five minutes, leads by 2.9 points between five and fifteen minutes, and leads by 12.0 points beyond fifteen minutes.
Direct inference is competitive when fifty frames suffice. The workspace pays off only when fixed frame access cannot keep up with video length.

\subsection{Case Study}

Figure~\ref{fig:case} illustrates how textual localization and visual verification work together.
The question asks for the payable total after one item is removed from a self-checkout list, and the correct value never appears in any text.
The agent searches the caption directory for checkout-related keywords and localizes the event to the minute from 09:00 to 10:00.
Reading the corresponding caption file confirms the self-checkout scene and the 38.49 total, but the captions record no per-item price.
The agent then passes the same temporal address to the visual tools, which browse the interval to locate the checkout screen and inspect it in high resolution, recovering the target item at 9.50 and yielding \(38.49-9.50=28.99\).
The key is to derive an actionable interval from text and pass it, together with a question-relevant query, to the visual tools for verification. This is precisely the role division in Table~\ref{tab:design}.
The trace also reflects the general pattern of tool use, in which the agent turns to costly visual verification only when text has narrowed the search but cannot supply the required detail.

A complementary failure trace exposes the boundary of this division.
A basketball question asks which player most likely completed a layup when the score stood at 81 to 80.
The score is the only anchor, and neither the captions nor the subtitles record it. They log 81 to 73 and 86 to 80 while skipping the state in between.
Falling back to the word layup, the agent spends fifteen iterations widening its queries, then inspects an earlier, unrelated layup and names the wrong player.
The visual observation is accurate, but the localization behind it is not.
Source-frame access can recover information omitted from text only once the interval has been approximately located.
Handling such cases would require the agent to recognize that a critical detail is missing from the workspace and to fall back earlier to a wider visual browse, rather than widening text queries alone. 

\section{Conclusion}

This work shows that a plain-text file-system workspace can serve as a competitive and practical foundation for long-video agents.
VideoFS materializes a video once into a time-addressed plain-text workspace, in which an agent localizes evidence through file search and reading and returns to the source frames for verification.
Results across three backbones and two datasets show consistently competitive accuracy at favorable measured online cost. 

\section{Acknowledgments}

This research is supported by the National Natural Science Foundation of China 62602626, Postdoctoral Fellowship Program of CPSF under Grant Number
GZC20260860 and the Fundamental and Interdisciplinary Disciplines Breakthrough Plan of the Ministry of Education of China under No.JYB2025XDXM103.

\bibliography{custom}

\end{document}